\pdfoutput=1
\documentclass[10pt,twocolumn,letterpaper]{article}

\usepackage[pagenumbers]{cvpr}

\usepackage{adjustbox}
\usepackage{cuted}
\newcommand{\ours}{PixelPrism\xspace}
\newcommand{\rf}[1]{\textcolor{gray}{#1}}
\usepackage{colortbl}
\definecolor{oursbg}{RGB}{231,240,253}
\newcommand{\oursrow}{\rowcolor{oursbg}}

\definecolor{cvprblue}{rgb}{0.21,0.49,0.74}
\usepackage[pagebackref,breaklinks,colorlinks,allcolors=cvprblue]{hyperref}

\title{PixelPrism\,\raisebox{-0.25em}{\includegraphics[height=1.2em]{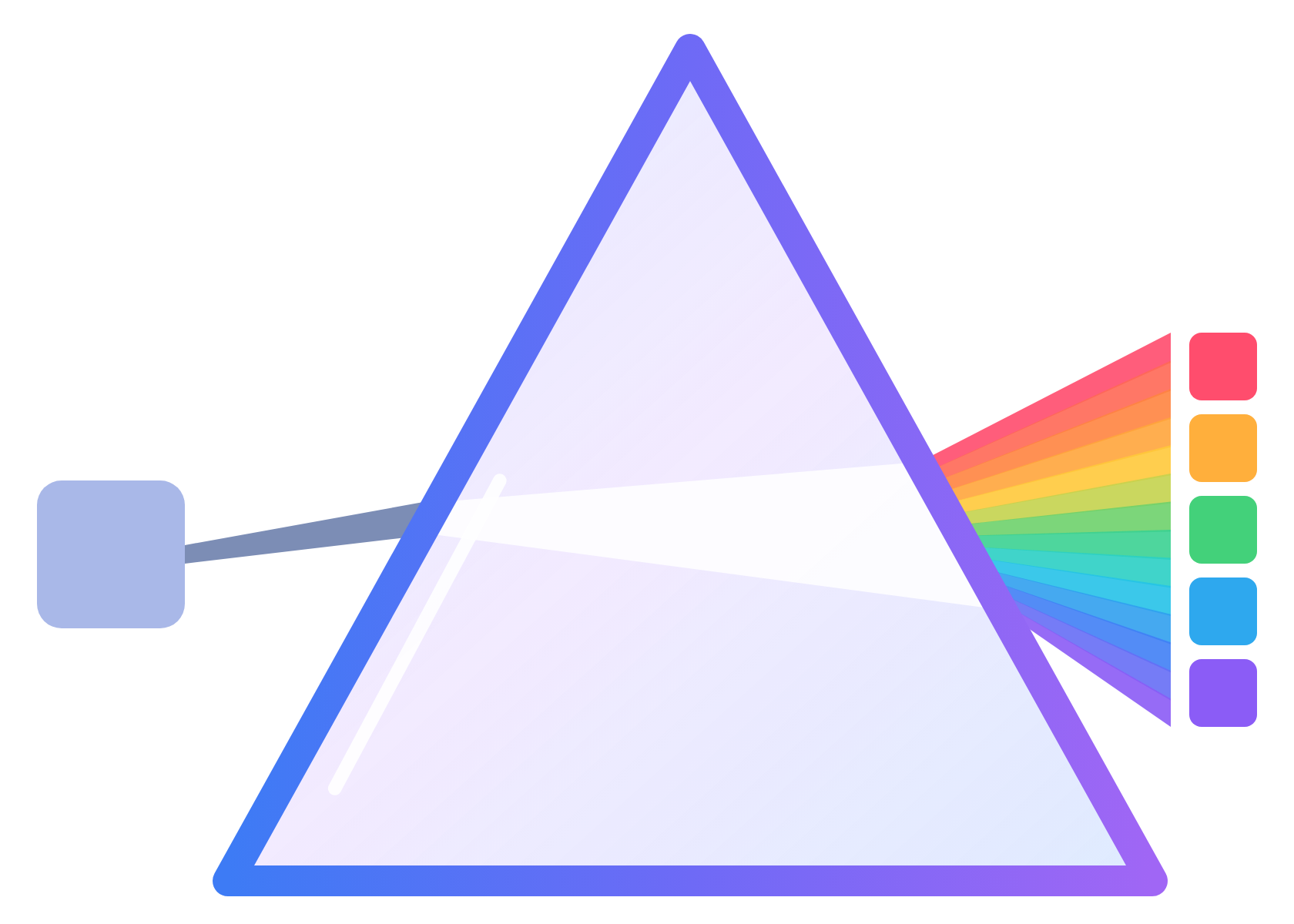}}\kern0.08em: Efficient High-Res Pixel Diffusion with High-Fidelity Preview}

\author{
Lehan Yang$^{1,2,*}$ \quad
Haitian Zheng$^{2}$ \quad
Zhifei Zhang$^{2}$ \quad
Daniel Lin$^{3}$\\
Yiwei Hu$^{2}$ \quad
Xin Lin$^{4}$ \quad
Zhe Lin$^{2}$ \quad
Sheng Li$^{1}$\\
$^{1}$University of Virginia \quad
$^{2}$Adobe Research \quad
$^{3}$Independent Researcher \quad
$^{4}$UC San Diego
\vspace{-12pt}
}

\begin{document}
% First-page note set in the bottom margin, so it takes no space from the text.
\AddToHookNext{shipout/foreground}{%
  \put(\dimexpr 1in+\hoffset+\oddsidemargin\relax,
       -\dimexpr 1in+\voffset+\topmargin+\headheight+\headsep+\textheight+17pt\relax)%
  {\normalfont\footnotesize\rlap{\raisebox{9pt}{\rule{0.4\columnwidth}{0.4pt}}}%
   \hspace*{1.5em}$^{*}$Work done during an internship at Adobe Research.}}
\maketitle
\begin{strip}
\centering
\includegraphics[width=\linewidth]{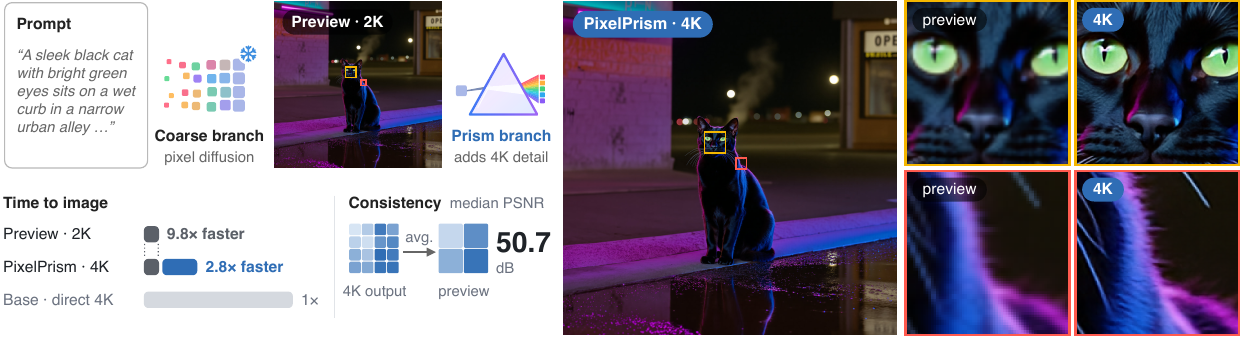}
\captionsetup{hypcap=false}
\captionof{figure}{\textbf{\ours turns a frozen pixel diffusion into a 4K generator.}
The coarse branch, a frozen pixel diffusion model trained at 1K, denoises at 2K, and its sample is the preview.
A prism branch trained for 1K$\rightarrow$2K adds the fine detail at 4K in the same sampling loop (yellow and red
boxes: zoom-ins of the preview and the 4K output).
Only the lightweight prism branch runs at 4K, so the preview arrives $9.8\times$ faster and the 4K image $2.8\times$
faster than the coarse model sampled directly at 4K.
Averaged to 2K, the 4K output matches its preview at a median PSNR of 50.7\,dB.}
\captionsetup{hypcap=true}
\label{fig:teaser}
\end{strip}

\begin{abstract}
Pixel diffusion models are strong text-to-image generators with high pixel-level fidelity.
However, most of them have not sufficiently addressed efficient high-resolution generation, and this inefficiency is more severe in practice, as a user may try several prompts and seeds but intend to keep only the most desirable image.
Existing solutions either use larger image patches, which lose fine detail, or upsample a low-resolution sample in a separate stage, which changes the desired content or adds little detail.
We observe that \emph{pixel space allows high-resolution generation to be decoupled across resolutions}.
Accordingly, we present \ours, a unified denoising framework with two branches.
Specifically, the coarse branch, a frozen pretrained pixel diffusion model, denoises the semantic structure at low resolution, and its sample is a \emph{generation preview}.
The following lightweight prism branch then adds the fine detail at high resolution, and closed-form timestep matching lets both branches denoise the same image in one sampling loop.
With DeCo and PRX-Pixel as the coarse branch, \ours samples $2.1\times$ faster than DeCo at 1K and $7.3\times$ faster than PRX-Pixel at 4K, while its output stays consistent with the preview.
\end{abstract}

\vspace{-5mm}
\section{Introduction}
\label{sec:intro}

Pixel diffusion models are trained end to end on raw pixels, without an autoencoder between the network and the image, and they are now strong text-to-image generators with high pixel-level fidelity~\cite{ma2026deco,yu2026pixeldit,ma2026pixelgen,li2026back,photoroom2026prx,cai2026hidream}.
However, most existing methods have not sufficiently addressed efficient high-resolution generation.
They are typically trained at 1K or below, since a larger image means more tokens and the computational cost of self-attention grows quadratically with the number of tokens~\cite{vaswani2017attention,peebles2023scalable,yu2026pixeldit}.
This inefficiency is more severe in practice, because a typical generative AI workflow is a process of trial and error: a user tries several prompts and seeds and keeps only the most desirable image.
When the goal is a high-resolution image, every trial is generated at high resolution, so most of the computation goes into images that are discarded.
This raises two questions.
\begin{itemize}
    \item \emph{How can a pixel diffusion model generate high-resolution images efficiently, without degrading pixel quality?}
    \item \emph{On top of that, how can a user explore prompts and seeds without generating a high-resolution image for every one of them?}
\end{itemize}

For the first question, the key design choice is the patch size: each image patch becomes one token of the transformer, so a smaller patch keeps more detail but produces more tokens.
PixelDiT analyzes this trade-off and settles on a patch size of $16\times16$ pixels~\cite{yu2026pixeldit}, while HiDream-O1 and L2P use larger patches to keep the token count low at higher resolutions~\cite{cai2026hidream,chen2026l2p}.
Larger patches, however, lose fine detail: when we convert DeCo to a patch size of 32, it samples 1K images $2.3\times$ faster, but its patch FID, a measure of local detail, degrades from 10.9 to 23.8.
Adjusting the patch size alone therefore cannot achieve both pixel quality and speed at high resolution.

For the second question, a natural approach is to first generate a low-resolution \emph{generation preview} and to bring only the image that the user picks to high resolution.
The picked preview can then be enlarged by an existing method, such as a cascade~\cite{ho2022cascaded,saharia2022photorealistic,guo2024make}, a super-resolution model~\cite{wang2021real,wu2024one}, or a re-noising pipeline~\cite{zheng2026multi} like DemoFusion~\cite{du2024demofusion}, which already treats its intermediate results as previews.
A good preview requires both \emph{consistency}, where the high-resolution image keeps the identity and structure of the preview, and \emph{high fidelity}, where it adds fine detail that the preview cannot show.
However, these methods see only the finished pixels of the preview: DemoFusion adds detail but lets the content drift, while MrFlow and super-resolution models stay consistent but add little detail or hallucinate content~\cite{wang2024exploiting,ren2025hallucination}.
Enlarging a finished preview therefore cannot achieve both consistency and high fidelity.

Our key observation is that \emph{pixel space allows high-resolution generation to be decoupled across resolutions}: the semantic structure is denoised at low resolution, and only the fine detail at high resolution.
This decoupling is exact in pixel space, because average pooling a noisy high-resolution image and rescaling it by a known factor yields a noisy low-resolution image at a known noise level~\cite{hoogeboom2023simple,hwang2024upsample}, whereas latent autoencoders are not naturally equivariant to spatial scaling~\cite{kouzelis2025eq}.
With this observation, a pretrained model can denoise the semantic structure at low resolution as is, with far fewer tokens, and its sample is the generation preview.
At high resolution, a lightweight network, which we call the \emph{prism branch}, only adds the fine detail, which recovers the pixel quality that large patches lose.
It does so in the same sampling process instead of in a separate stage, which yields a unified denoising framework where the image stays consistent with the preview while gaining fidelity.

Based on this observation, we present \textbf{\ours}, a pixel diffusion model that addresses both questions, generating high-resolution images efficiently while offering a generation preview at the computational cost of a low-resolution sample.
Its \emph{coarse branch} leverages a pretrained pixel diffusion model to denoise the pooled image, with $4\times$ fewer tokens than at the output resolution for $2\times$ upsampling and $16\times$ fewer for $4\times$ upsampling.
Building on the coarse branch, its prism branch further adds detail at a granularity of $4\times4$ pixels at every step.
Because pooling also lowers the noise level, we match the timesteps of the two branches in closed form.
This matching lets both branches start from the same noise and denoise the same image step by step, resulting in a unified denoising framework.
It requires neither a re-noising pass~\cite{du2024demofusion,zheng2026multi}, which can shift the identity and structure shown in the preview, nor a separate upsampling stage~\cite{ho2022cascaded,saharia2022photorealistic,wang2021real,wu2024one}, which sees only the finished pixels of the preview and can hallucinate content~\cite{ren2025hallucination}.
Decoupling structure and detail across resolutions also distinguishes \ours from DeCo, PixelDiT and L2P, which add pixel-level modules for fine detail at a single resolution~\cite{ma2026deco,yu2026pixeldit,chen2026l2p,guo2026pixelu}, so the number of their tokens still grows with the image size.

For the first question, with DeCo as the coarse branch, \ours samples 1K images $2.1\times$ faster than DeCo sampled directly at 1K.
It is nearly as fast as DeCo with a patch size of 32 but keeps more fine detail, with a patch FID of 14.4 against 23.8.
The speed-up grows with the output size: with the 1K model PRX-Pixel~\cite{photoroom2026prx} as the coarse branch, \ours generates 4K images $7.3\times$ faster than PRX-Pixel sampled directly at 4K.
We further show that training is efficient, since the coarse branch can be any off-the-shelf pixel diffusion model kept frozen and only the prism branch is trained, which takes 82 H100-hours with DeCo.

For the second question, the user can explore with previews from the coarse branch alone, and the prism branch then runs from its cached outputs only for the images worth keeping.
For consistency, the 1K output on DeCo, averaged back to the preview size, matches the preview at 37\,dB PSNR, and at 2K \ours matches its preview at 39\,dB, compared with 21\,dB for DemoFusion on SDXL.
For high fidelity, \ours adds more detail than super-resolution models, which also change the same preview more.

Our contributions are as follows:
\begin{itemize}
    \item The observation that pixel space allows high-resolution generation to be decoupled across resolutions, which enables both efficient generation and a generation preview.
    \item \ours, a unified denoising framework for pixel diffusion whose coarse and prism branches, synchronized by closed-form timestep matching, generate a high-resolution image and its preview in one sampling loop.
    \item Curriculum training, in which only the prism branch is trained at the target resolution and the coarse branch can be any off-the-shelf pixel diffusion model.
    \item Extensive experiments on several pixel diffusion models at 1K, 2K and 4K, against native generation, staged pipelines and six super-resolution models.
\end{itemize}

\section{Related Work}
\label{sec:related}

\noindent\textbf{Pixel diffusion models.}
Pixel diffusion models trade detail against cost through the patch size.
Small-patch models add a pixel-level module for fine detail~\cite{ma2026deco,yu2026pixeldit,wang2026pixnerd}, and
large-patch models keep the token count low~\cite{li2026back,minit2i2026,cai2026hidream,chen2026l2p}.
Other work improves the training objective~\cite{ma2026pixelgen,yang2026pixeldense,lin2026dma} or scales one network to
$1024^2$~\cite{cai2026iris,photoroom2026prx,crowson2024scalable,hoogeboom2025simpler}.
All of them use one patch size at one resolution, whereas \ours splits the image across two resolutions and can take
any of them as its coarse branch.
SSG~\cite{fu2026frozen} also trains a small head on a frozen pixel-level DiT, but to guide it at its own resolution.

\noindent\textbf{High-resolution generation.}
Native approaches retrain the whole model at the target size, up to
4K~\cite{chen2024pixart,xie2025sana,zhang2025diffusion,ye2026ultraflux}.
Training-free methods repair a model sampled beyond its training size, by changing the receptive
field~\cite{he2024scalecrafter} or by guiding the large image with a small sample~\cite{du2024demofusion,bu2026hiflow,kim2025diffusehigh}.
Both run the full model on every high-resolution token.

\noindent\textbf{Previews, staged generation and super-resolution.}
A preview helps only if the final image keeps what it shows.
Few-step distilled models give fast drafts~\cite{luo2023latent,sauer2024adversarial}, but the full model then generates a different
image.
Cascades generate a small or compressed sample and enlarge it with further trained
stages~\cite{ho2022cascaded,saharia2022photorealistic,ramesh2022hierarchical,pernias2024wurstchen,lu2026pid}.
Other pipelines reuse one generator but finish its low-resolution sample first, then re-noise and denoise the
upsampled image~\cite{du2024demofusion,guo2024make,zheng2026multi}.
Super-resolution
models~\cite{wang2021real,saharia2022image,wang2024exploiting,wu2024one,sun2025pixel,wang2026seedvr2,fang2026one,yang2024inf} also
start from the finished pixels alone, so they must infer again what each region depicts, and they add little detail or
hallucinate content~\cite{ren2025hallucination}.
In \ours the preview is the sample of the coarse branch, and the prism branch finishes the same image in the same
loop, with one model and no re-noising.

\noindent\textbf{Multi-resolution diffusion.}
Relay and pyramidal models switch resolution during sampling and re-noise at each
switch~\cite{teng2024relay,jin2025pyramidal,chen2025pixelflow}, and multi-scale models train all resolutions of one network from
scratch~\cite{gu2024matryoshka,zhao2026laplacian}.
Noise schedules are shifted with resolution~\cite{chen2023importance,hoogeboom2023simple,esser2024scaling}, and upsample
guidance~\cite{hwang2024upsample} derives the pooling relation that we use.
\ours uses this relation to run two resolutions in one loop at matched times and to train them as a curriculum that
reuses a pretrained low-resolution model.

\section{Method}
\label{sec:method}

\begin{figure*}[t]
  \centering
  \includegraphics[width=0.95\linewidth]{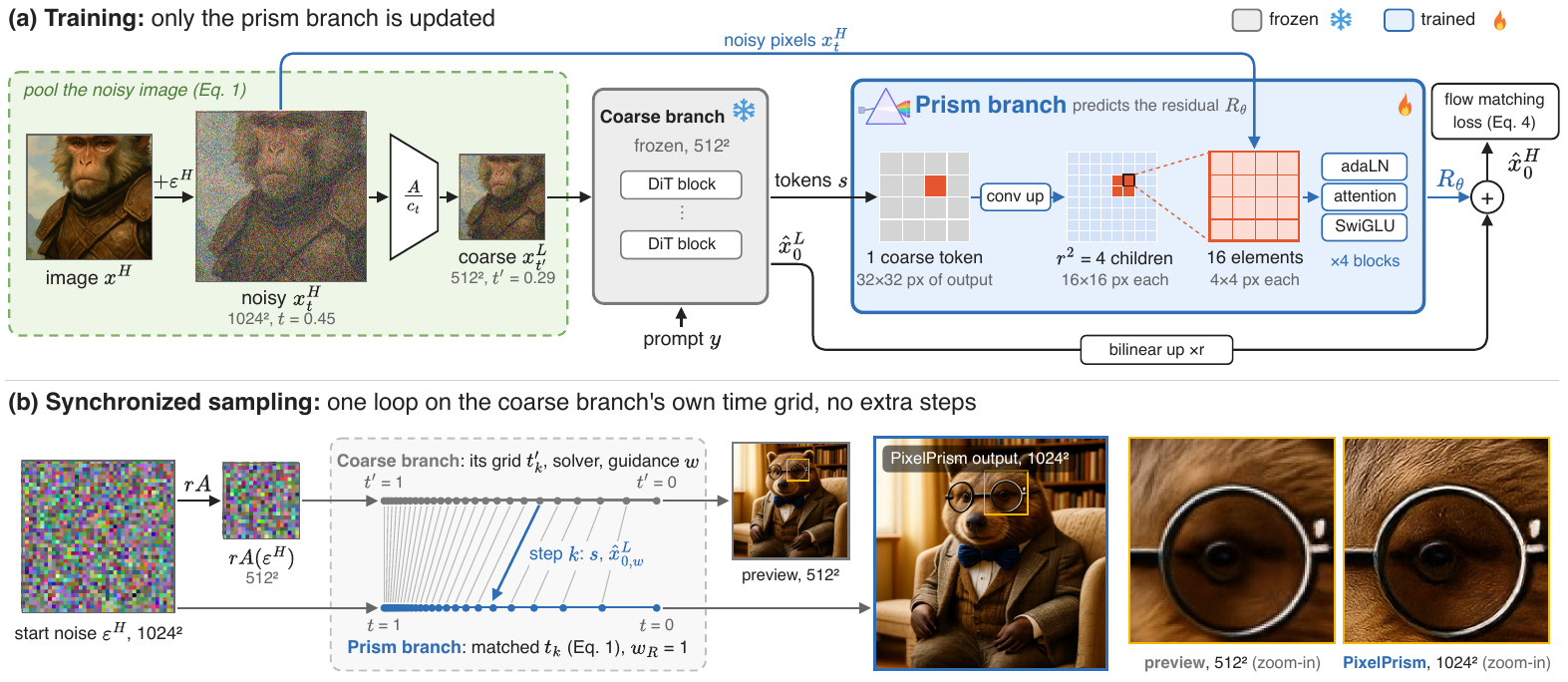}
  \vspace{-2mm}
  \caption{\textbf{\ours denoises one image with two branches.} (a) Training: the noisy high-resolution image is pooled into the input of the coarse branch at the matched time. The prism branch splits each coarse token into $r^2$ children, works on $4\times4$-pixel elements inside each child, and predicts a residual on the upsampled coarse estimate.
  With a frozen base, only the prism branch is trained.
  (b) Synchronized sampling: both branches run in one loop at matched times $t'_k$ and $t_k$.
  The sample of the coarse branch is the preview, and the prism branch adds the detail (zoom,
  right).}
  \label{fig:method}
  \vspace{-4mm}
\end{figure*}

As shown in \cref{fig:method}, given a text prompt $y$, \ours generates a low-resolution preview and a
high-resolution image in one sampling loop.
A coarse branch, a pixel-level DiT at low resolution, denoises the average-pooled image, and its sample is the preview.
A light prism branch reads the coarse tokens and the noisy high-resolution image, and generates the detail that pooling removes.
The coarse branch can be a frozen pretrained pixel-level DiT, which we call the base.
With $r$ the ratio between the two resolutions, we use $r=2$, from $512^2$ to $1024^2$, as the running example.

\subsection{Preliminaries}
\label{sec:method_prelim}

For a clean image $x$ and noise $\varepsilon\sim\mathcal{N}(0,I)$, flow
matching~\cite{liu2022flow,lipman2022flow,esser2024scaling} defines the noisy image $x_t=(1-t)\,x+t\,\varepsilon$ at
time $t\in[0,1]$ and trains a network to predict the velocity $v=\varepsilon-x$, which also gives its estimate of the
clean image, $\hat{x}_0=x_t-t\,\hat{v}$.
A sampler integrates $\hat{v}$ from $t=1$ to $t=0$, with classifier-free guidance (CFG)~\cite{ho2022classifier} of
scale $w$.
A pixel DiT~\cite{ma2026deco,yu2026pixeldit} embeds each $p\times p$ patch of the noisy image as one token, and
we use two outputs of each call: the clean-image estimate $\hat{x}_0$ and the last block tokens $s$.

\subsection{Decoupling across resolutions}
\label{sec:method_pool}

In pixel space, high-resolution generation can be decoupled across resolutions: the semantic structure is denoised at low resolution, and only the fine detail at high resolution.
Both the input and the objective split exactly.

\noindent\textbf{Timestep matching.}
Let $x^H$ be the high-resolution image, $A$ average pooling over $r\times r$ blocks, and $x^L=A(x^H)$ the coarse
image.
Pooling averages $r^2$ independent noise values, so $A(\varepsilon^H)=\varepsilon^L/r$ with
$\varepsilon^L\sim\mathcal{N}(0,I)$.
The pooled noisy image $A(x^H_t)=(1-t)\,x^L+(t/r)\,\varepsilon^L$, divided by the sum of its coefficients $c_t=1-t+t/r$, gives~\cite{hwang2024upsample}
\begin{equation}
\begin{aligned}
  x^L_{t'} &= \frac{A(x^H_t)}{c_t} = (1-t')\,x^L + t'\,\varepsilon^L,\\
  t' &= \frac{t}{r-(r-1)\,t} \;\Longleftrightarrow\; t = \frac{r\,t'}{1+(r-1)\,t'}.
\end{aligned}
  \label{eq:pool}
\end{equation}
The result is the coarse image under standard Gaussian noise at a lower noise level $t'\le t$, the input the coarse
branch was trained on, and the second line matches every coarse time with a high-resolution time.
This timestep matching equals the shift that SD3 uses for $r^2$ times as many pixels~\cite{esser2024scaling}, but here
it follows from pooling, so the prism branch needs no schedule of its own.

\noindent\textbf{Loss split.}
The same relation splits the objective.
For any estimate $\hat{x}^H_0$ with velocity $\hat{v}^H=(x^H_t-\hat{x}^H_0)/t$, let $\hat{v}^L$ be the velocity of its pooled version $A(\hat{x}^H_0)$ at the coarse time $t'$, and let $Q$ subtract from each pixel the mean of its $r\times r$ block.
As we prove in the supplement, the error splits into block means and detail:
\begin{equation}
  \big\|\hat{v}^H - v^H\big\|^2 = \frac{1}{c_t^2}\,\big\|\hat{v}^L - v^L\big\|^2
  + \big\|Q\big(\hat{v}^H - v^H\big)\big\|^2 .
  \label{eq:split}
\end{equation}
Here $v^H$ and $v^L$ are the true velocities at the two resolutions.
The first term is the flow-matching loss of the pooled estimate at low resolution, weighted by a function of $t$ alone, so a coarse branch trained at low resolution optimizes this part of the objective at low-resolution cost, and the detail is left for the prism branch.

\subsection{The prism branch}
\label{sec:method_plug}

The prism branch runs on $r^2$ times as many pixels as the coarse branch, so it must be light.
It can be light because the coarse tokens already encode what each patch depicts, and the prism branch only adds detail to them.

\noindent\textbf{Residual on the coarse estimate.}
The prism branch predicts the clean high-resolution image as
\begin{equation}
  \hat{x}^H_0 = \mathrm{up}\big(\hat{x}^L_0\big) + R_\theta\big(x^H_t,\, t,\, s\big),
  \label{eq:residual}
\end{equation}
where $\mathrm{up}$ is bilinear upsampling by $r$, and $\hat{x}^L_0$ and $s$ come from the coarse call at the matched time $t'$.
The output of $R_\theta$ is initialized to zero, so the prism branch learns only what upsampling misses.

\noindent\textbf{From coarse tokens to $4\times4$ elements.}
A coarse token covers $rp\times rp$ pixels of the output, which is too coarse for fine detail.
The prism branch therefore splits each coarse token into $r^2$ children, one per $p\times p$ patch of the output, and a
convolutional upsampler computes the condition of each child from the surrounding coarse tokens, so the children of
one token receive different conditions.
Inside each child, it works on elements of $4\times4$ pixels, each embedded from its noisy pixels.
The prism branch stacks pixel-transformer blocks in the design of PixelDiT~\cite{yu2026pixeldit}: each block modulates every element by the condition of its child, applies self-attention across the children with one vector per child, and applies a feed-forward layer to every element.
Attention lets a texture continue across patch borders, and the prism branch stays light with only four such blocks.
The prompt reaches the prism branch only through the coarse tokens, and the supplement gives the architecture.

\subsection{Curriculum training and synchronized sampling}
\label{sec:method_tandem}

\noindent\textbf{Training.}
The loss split turns training into a curriculum: the coarse branch is trained first at low resolution and then frozen, a stage that a pretrained base skips, and only the prism branch is trained at the target resolution.
For a training image $x^H$, we draw $t$ and $\varepsilon^H$, pool the noisy image $x^H_t$ into the coarse input by
\cref{eq:pool}, predict $\hat{x}^H_0$ by \cref{eq:residual}, and minimize the flow-matching loss of its velocity $\hat{v}^H$ at high resolution over the parameters $\theta$ of the prism branch,
\begin{equation}
  \mathcal{L}(\theta) = \mathbb{E}_{x^H,\varepsilon^H,t}\,\big\|\hat{v}^H - v^H\big\|^2 .
  \label{eq:loss}
\end{equation}

\noindent\textbf{LR blur.}
The samples of the coarse branch are usually smoother than pooled real images, and a prism branch trained only on pooled real images adds too little detail to them.
For a random half of the training images, we therefore blur the clean coarse image with a Gaussian kernel of random
width before noising it.
The target stays the sharp $x^H$, and the noise stays the same at both resolutions.

\noindent\textbf{Sampling.}
Both branches start from one noise draw, $x^H=\varepsilon^H$ and $x^L=r\,A(\varepsilon^H)$, and stay synchronized by the timestep matching.
The coarse branch runs its own sampler, with its time grid $t'_1>\dots>t'_K$, its solver and its guidance.
As listed in Algorithm~1 in the supplement, at step $k$ the prism branch reads the tokens of the same coarse call and predicts $\hat{x}^H_0$ at the matched time $t_k$, and the same solver moves $x^H$ to $t_{k+1}$, so the loop needs no extra call of the coarse branch and no re-noising.

\noindent\textbf{Generation preview.}
The coarse branch never reads the high-resolution image, so it samples exactly as it does alone, and its sample is the generation preview.
It can therefore run first and cache its estimates and tokens, from which the prism branch later generates the same high-resolution image.
The image stays consistent with the preview: at matched times a first-order solver step commutes with pooling, so the loop accumulates no drift between the two branches, as shown in the supplement.

\noindent\textbf{Guidance.}
The coarse image already carries the prompt, so we guide only the coarse estimate:
$\hat{x}^H_0=\mathrm{up}(\hat{x}^L_{0,w})+R_y$, where $\hat{x}^L_{0,w}$ is the guided coarse estimate and $R_y$ the
residual computed from the conditional coarse tokens, so the prism branch runs once per step.
This is a residual guidance scale of $w_R=1$; a larger $w_R$, defined in the supplement, overshoots at strong edges,
as shown in \cref{tab:abl_sampling}.

\subsection{Other pixel-level DiTs and higher resolutions}
\label{sec:method_ext}

\noindent\textbf{Off-the-shelf bases.}
The prism branch needs only a clean-image estimate and last-block tokens, which every pixel-level DiT computes, so we use DeCo, PixelGen, PixelDiT and PRX-Pixel as frozen bases without changing them~\cite{ma2026deco,ma2026pixelgen,yu2026pixeldit,photoroom2026prx}.

\noindent\textbf{Higher resolutions.}
\Cref{eq:pool} holds for any ratio $r$, so the same design reaches 2K and 4K: a prism branch is trained for a larger ratio, run on a coarse branch that samples above its training resolution, or applied twice with no training at 4K, as detailed in the supplement.

\section{Experiments}
\label{sec:exp}

\providecommand{\oursn}[1]{\ours\unskip$_{#1}$}

We first compare \ours with native generation, staged sampling and super-resolution at 1K resolution.
We then apply the same prism branch to other bases and to 2K and 4K outputs, and close with ablations.

\begin{table*}[t]
\centering
\footnotesize
\setlength{\tabcolsep}{4.5pt}

\begin{adjustbox}{max width=\linewidth}
\begin{tabular}{@{}lcccccccccc@{}}
\toprule
 & \multicolumn{2}{c}{Cost} & \multicolumn{3}{c}{Detail (local)} & Quality & \multicolumn{2}{c}{Fidelity to the base} & \multicolumn{2}{c}{Prompt alignment} \\
\cmidrule(lr){2-3} \cmidrule(lr){4-6} \cmidrule(lr){7-7} \cmidrule(lr){8-9} \cmidrule(l){10-11}
Method & Train (H100-h)\,$\downarrow$ & Time (s)\,$\downarrow$ & pFID$_\text{4o}$\,$\downarrow$ & pFD$_\text{DINOv2}$\,$\downarrow$ & pFID$_\text{photo}$\,$\downarrow$ & NIQE\,$\downarrow$ & FID$_\text{b}$\,$\downarrow$ & Cons.\ (dB)\,$\uparrow$ & DPG\,$\uparrow$ & GenEval\,$\uparrow$ \\
\midrule
\rf{DeCo@512, reported~\cite{ma2026deco}} & & & & & &  & & & \rf{81.4} & \rf{0.86} \\
\rf{DeCo@512, rerun (+ bilinear)} & \rf{0} & \rf{1.12} & \rf{22.96} & \rf{153.4} & \rf{50.59} & \rf{6.67} & \rf{0.25} & \rf{42.02} & \rf{82.25} & \rf{0.826} \\
\midrule
\multicolumn{11}{l}{\rf{\textit{Reference: native $1024^2$ generation}}} \\
\rf{DeCo@1024, training-free~\cite{ma2026deco}} & \rf{0} & \rf{3.91} & \rf{22.61} & \rf{176.3} & \rf{41.54} & \rf{4.90} & \rf{14.84} & \rf{14.89} & \rf{80.04} & \rf{0.721} \\
\rf{DeCo-FT@1024, same compute} & \rf{84.2} & \rf{3.90} & \rf{10.93} & \rf{106.6} & \rf{37.79} & \rf{4.39} & \rf{8.04} & \rf{13.14} & \rf{81.30} & \rf{0.832} \\
\rf{DeCo-FT@1024, patch 32} & \rf{97.4} & \rf{1.73} & \rf{23.76} & \rf{128.1} & \rf{39.75} & \rf{5.27} & \rf{9.68} & \rf{12.34} & \rf{81.15} & \rf{0.844} \\
\rf{PixelDiT-1024~\cite{yu2026pixeldit}} & \rf{-} & \rf{3.12} & \rf{31.16} & \rf{207.0} & \rf{51.05} & \rf{4.98} & \rf{-} & \rf{-} & \rf{83.29} & \rf{0.697} \\
\midrule
\multicolumn{11}{l}{\textit{Staged generation}} \\
MrFlow~\cite{zheng2026multi} (FLUX.1-dev~\cite{labs2024flux}) & - & 3.02 & 23.21 & 200.2 & 44.86 & 5.43 & 1.68 & 33.55 & 81.03 & 0.643 \\
HiFlow~\cite{bu2026hiflow} (FLUX.1-dev) & - & 17.97 & 22.95 & 188.0 & \underline{41.62} & \textbf{4.37} & 2.72 & 25.26 & 82.39 & 0.622 \\
\midrule
\multicolumn{11}{l}{\textit{Preview from the same model (FLUX.1-dev, $1024^2$, 50 steps)}} \\
Two resolutions ($512^2$, then $1024^2$) & - & 32.96 & 22.48 & 187.0 & 44.15 & 4.78 & 5.58 & 15.60 & 83.92 & 0.676 \\
Fewer steps (20, then 50) & - & 34.75 & 22.48 & 187.0 & 44.15 & 4.78 & 4.31 & 17.13 & 83.92 & 0.676 \\
Intermediate estimate (step 20 of 50) & - & 24.91 & 22.48 & 187.0 & 44.15 & 4.78 & 16.76 & 23.48 & 83.92 & 0.676 \\
\midrule
\multicolumn{11}{l}{\textit{Post-hoc super-resolution of DeCo@512}} \\
Real-ESRGAN~\cite{wang2021real} & - & \textbf{1.20} & 20.50 & 170.7 & 50.43 & 5.79 & 0.99 & \underline{35.20} & 81.89 & 0.809 \\
OSEDiff~\cite{wu2024one} & - & 1.75 & \underline{15.92} & \underline{156.8} & 48.56 & 5.23 & 3.09 & 27.72 & 81.00 & 0.809 \\
PiSA-SR~\cite{sun2025pixel} & - & \underline{1.58} & 16.05 & 157.4 & 48.19 & 5.18 & 3.03 & 29.15 & 81.26 & 0.816 \\
ODTSR~\cite{fang2026one} & - & 5.70 & 19.00 & 160.1 & 52.89 & 5.22 & 3.46 & 28.71 & 81.48 & 0.812 \\
SeedVR2-3B~\cite{wang2026seedvr2} & - & 2.51 & 19.34 & 168.5 & 48.96 & 5.01 & 2.43 & 30.24 & 81.93 & 0.817 \\
Inf-DiT~\cite{yang2024inf} & - & 51.70 & 19.40 & 165.3 & 41.64 & 4.87 & \textbf{0.48} & 33.94 & 82.21 & 0.821 \\
\midrule
\oursrow \ours & 81.6 & 1.89 & \textbf{14.40} & \textbf{127.9} & \textbf{39.38} & \underline{4.43} & \underline{0.91} & \textbf{36.99} & 81.98 & 0.818 \\

\oursrow \oursn{13} & 81.6 & 1.50 & 15.74 & 131.8 & 41.13 & 4.68 & 0.47 & 39.86 & 81.88 & 0.822 \\
\oursrow \oursn{7} & 81.6 & 1.33 & 16.89 & 138.1 & 42.86 & 5.23 & 0.30 & 41.45 & 81.93 & 0.826 \\
\bottomrule
\end{tabular}
\end{adjustbox}
\caption{\textbf{Text-to-image generation at $1024^2$ on G10k.} We compare \ours with staged sampling and
super-resolution of DeCo@512, which reach $1024^2$ from $512^2$ generation, and with three previews that FLUX.1-dev
gives of its own $1024^2$ image: a $512^2$ run on the pooled noise, a 20-step run, and the intermediate estimate at
step 20. For HiFlow and the FLUX.1-dev rows, the base is the row's own preview. \rf{Gray}: references, not ranked.
\oursn{n}: a faster setting, not ranked, in which the prism branch runs only on the last $n$ of the 25 steps.
\textbf{Bold} / \underline{underlined}: best / second best. Prompt alignment is set by the base and is not ranked.}
\label{tab:main}
\vspace{-4mm}
\end{table*}

\begin{figure*}[t]
\centering

\includegraphics[width=\linewidth]{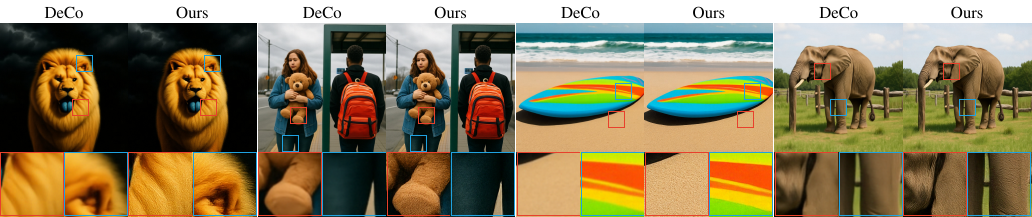}
\vspace{-5mm}
\caption{\textbf{\ours adds fine texture to DeCo's image and keeps its composition.} DeCo: its $512^2$ sample,
upsampled bilinearly to $1024^2$. \ours: the $1024^2$ image of the same sampling run. Zooms: $4\times$, at the red and blue boxes.}
\vspace{-2mm}
\label{fig:cmp_bilinear}
\end{figure*}

\subsection{Setup}
\label{sec:exp_setup}

\noindent\textbf{Implementation.}
The main base is DeCo~\cite{ma2026deco}, a pixel-level DiT at 512 resolution, with our 250M prism branch.
We also use PixelGen~\cite{ma2026pixelgen}, PixelDiT~\cite{yu2026pixeldit}, PRX-Pixel~\cite{photoroom2026prx} and a 3B in-house
pixel-level DiT.
We train on BLIP3o-60k~\cite{chen2025blip3} for 1K outputs and on in-house images for 2K.

\noindent\textbf{Evaluation.}
We generate one image for each of 10{,}000 prompts from ShareGPT-4o-Image~\cite{chen2025sharegpt}, a set we call G10k.
Detail is measured on native-resolution crops by patch FID against generated and photographic references,
pFID$_\text{4o}$ and pFID$_\text{photo}$, by the DINOv2 distance pFD$_\text{DINOv2}$ and by NIQE~\cite{mittal2012making}.
Fidelity to the base compares the average-pooled output with the base's image by FID and PSNR, listed as FID$_\text{b}$
and Cons.
Prompt alignment uses DPG-Bench~\cite{hu2024ella} and GenEval~\cite{ghosh2023geneval}, and time is measured on one A100.
To limit compute, the higher-resolution experiments and the ablations use 1{,}000 prompts randomly sampled from G10k, so their scores are not comparable with \cref{tab:main}.
Patch FIDs are higher on the subset, where fewer images estimate the statistics.
The supplement gives all details.

\subsection{Comparison at 1K resolution}
\label{sec:exp_main}

As shown in \cref{tab:main}, \ours adds the most local detail among the methods that stay faithful to DeCo's $512^2$ image.
Its patch FIDs and DINOv2 distance are the lowest of all staged and super-resolution methods, with a pFID$_\text{4o}$
of 14.40 against 15.92 for the next best.
Unlike super-resolution, the prism branch reads the base's tokens at every noise level and knows what each patch depicts.
In \cref{fig:cmp_bilinear}, it adds the texture of fur, plush, sand and skin to DeCo's image without changing what
the image shows, while the super-resolution models leave the same regions smooth, as shown in Fig.~7 in
the supplement.

Averaged back to $512^2$, the output matches DeCo's own sample at 36.99\,dB, closer than any other method, whereas
DeCo sampled directly at $1024^2$ changes the semantic structure and falls to 14.89\,dB.
The coarse branch is the base's own sampler, so on all 1{,}000 ablation prompts its $512^2$ image is byte-identical to
the one DeCo samples alone.
\ours also keeps DeCo's prompt alignment, while DeCo@1024 loses it on both DPG and
GenEval.

Fine-tuning DeCo itself at $1024^2$ generates a different image: its output is 13\,dB from DeCo's $512^2$ sample, so it offers no preview, and it samples $2.1\times$ slower.
At a comparable speed, DeCo fine-tuned with 32-pixel patches has a pFID$_\text{4o}$ of 23.76, against 14.40 for \ours.

At 1.89\,s per image, \ours is $2.1\times$ faster than DeCo at $1024^2$, since the base stays on its $512^2$ grid, and
no faster method reaches a lower patch FID, as shown in \cref{fig:speed}c.
On real photographs averaged to $512^2$, the prism branch restores the original with half the LPIPS of the best
super-resolution model, 0.094 against 0.192, as reported in Tab.~8 in the supplement.

\noindent\textbf{A faster setting.}
The base fixes the semantic structure in the first steps of the loop without any help from the prism branch, so the prism branch can join later.
We run the base alone for the first 12 or 18 of the 25 steps, start the high-resolution image from the base's current
estimate, and run the prism branch on the remaining steps, listed as \oursn{13} and \oursn{7} in \cref{tab:main}.
The $512^2$ image does not change.
At 1.50\,s per image, \oursn{13} is faster than every diffusion-based super-resolution model and has a lower patch
FID than all six.

\begin{figure}[t]
\centering

\includegraphics[width=\linewidth]{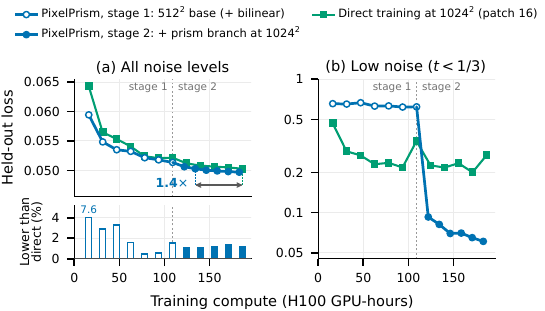}
\caption{\textbf{\ours converges faster than direct training at $1024^2$.} Held-out loss at $1024^2$ against training
compute, with both models trained from random initialization. \ours trains the $512^2$ base in stage 1, scored with
bilinear upsampling, and the prism branch on the frozen base in stage 2. (a) All noise levels; the bars give how much lower
the loss of \ours is at equal compute. (b) Low noise, where the detail is decided.}
\label{fig:conv}
\vspace{-6mm}
\end{figure}

\noindent\textbf{Training cost.}
\ours is also cheaper to train than a pixel-level DiT at the target resolution.
On DeCo, the prism branch trains in 82 H100-hours.
To compare without a pretrained base, we train both branches from random initialization, first DeCo at $512^2$ and
then the prism branch on the frozen result, against the same network trained directly at $1024^2$.
As shown in \cref{fig:conv}a, \ours has the lower held-out loss at every checkpoint of equal compute and reaches the
final loss of direct training with $1.4\times$ less compute.
At low noise, where the detail is decided, the gap is far larger, as shown in \cref{fig:conv}b.

\subsection{Other bases and higher resolutions}
\label{sec:exp_highres}

\begin{figure*}[t]
\centering

\includegraphics[width=\linewidth]{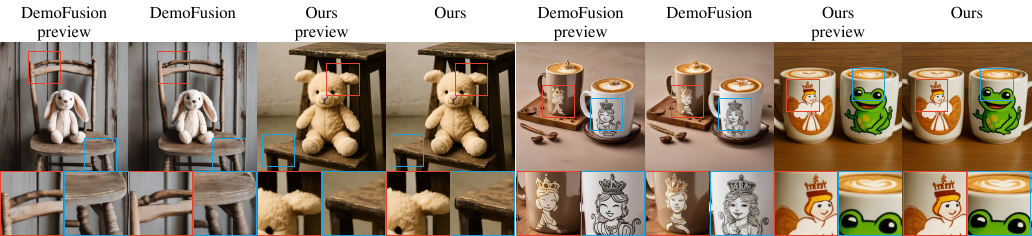}
\vspace{-6mm}
\caption{\textbf{\ours keeps its preview, while DemoFusion changes it.} Each method with its own preview and output:
DemoFusion on SDXL from $1024^2$ to $2048^2$, and \ours on DeCo from $512^2$ to $1024^2$. DemoFusion redraws the back
and the seat of the chair and the figures on the cups; \ours keeps the content of its preview and adds detail to it.}
\vspace{-3mm}
\label{fig:cmp_demofusion}
\end{figure*}

\begin{table*}[t]
\centering
\footnotesize
\setlength{\tabcolsep}{4pt}
\providecommand{\oc}{\cellcolor{oursbg}}

\begin{adjustbox}{max width=\linewidth}
\begin{tabular}{@{}lcccc@{\hspace{16pt}}lcccc@{}}
\toprule
 & Cost & \multicolumn{2}{c}{Detail (local)} & Fidelity & & Cost & \multicolumn{2}{c}{Detail (local)} & Fidelity \\
\cmidrule(lr){2-2} \cmidrule(lr){3-4} \cmidrule(lr){5-5} \cmidrule(lr){7-7} \cmidrule(lr){8-9} \cmidrule(l){10-10}
Method & Time (s)\,$\downarrow$ & pFID$_\text{photo}$\,$\downarrow$ & pFD$_\text{photo}$\,$\downarrow$ & Cons.\ (dB)\,$\uparrow$ & Method & Time (s)\,$\downarrow$ & pFID$_\text{photo}$\,$\downarrow$ & pFD$_\text{photo}$\,$\downarrow$ & Cons.\ (dB)\,$\uparrow$ \\
\midrule
\multicolumn{5}{@{}l@{\hspace{16pt}}}{\textit{DeCo~\cite{ma2026deco} ($512^2$) $\rightarrow$ $2048^2$}} & \multicolumn{5}{@{}l@{}}{\textit{PRX-Pixel~\cite{photoroom2026prx} ($1024^2$) $\rightarrow$ $2048^2$}} \\
\rf{DeCo@512 + bilinear} & \rf{1.12} & \rf{70.12} & \rf{530.8} & \rf{42.11} & \rf{PRX-Pixel@1024 + bilinear} & \rf{19.28} & \rf{57.66} & \rf{563.4} & \rf{41.32} \\
\rf{DeCo@2048, direct} & \rf{19.86} & \rf{n/a} & \rf{n/a} & \rf{-} & \rf{PRX-Pixel@2048, direct} & \rf{143.95} & \rf{45.24} & \rf{568.1} & \rf{-} \\
Real-ESRGAN~\cite{wang2021real} & \textbf{1.43} & 72.73 & 588.8 & 35.18 & Real-ESRGAN & \textbf{19.61} & 55.63 & 593.0 & 33.86 \\
\oc \ours & \oc 4.67 & \oc \textbf{47.94} & \oc \textbf{464.0} & \oc \textbf{38.67} & \oc \ours & \oc 23.23 & \oc \textbf{52.25} & \oc \textbf{558.2} & \oc \textbf{38.85} \\
\midrule
\multicolumn{5}{@{}l@{\hspace{16pt}}}{\textit{PixelGen~\cite{ma2026pixelgen} ($512^2$) $\rightarrow$ $1024^2$}} & \multicolumn{5}{@{}l@{}}{\textit{PRX-Pixel ($1024^2$) $\rightarrow$ $4096^2$}} \\
\rf{PixelGen@512 + bilinear} & \rf{0.96} & \rf{55.84} & \rf{609.3} & \rf{41.33} & \rf{PRX-Pixel@1024 + bilinear} & \rf{19.28} & \rf{68.94} & \rf{584.5} & \rf{41.34} \\
\rf{PixelGen@1024, direct} & \rf{3.10} & \rf{49.44} & \rf{621.9} & \rf{-} & \rf{PRX-Pixel@4096, direct} & \rf{1163.11} & \rf{n/a} & \rf{n/a} & \rf{-} \\
Real-ESRGAN & \textbf{1.04} & 51.52 & 612.8 & 35.12 & Real-ESRGAN & \textbf{20.55} & 70.20 & 629.5 & 33.33 \\
\oc \ours & \oc 1.70 & \oc \textbf{45.28} & \oc \textbf{580.3} & \oc \textbf{35.18} & \oc \ours & \oc 160.42 & \oc \textbf{65.25} & \oc \textbf{584.2} & \oc \textbf{38.85} \\
\midrule
\multicolumn{5}{@{}l@{\hspace{16pt}}}{\textit{PixelDiT~\cite{yu2026pixeldit} ($1024^2$) $\rightarrow$ $2048^2$}} & \multicolumn{5}{@{}l@{}}{\textit{SDXL~\cite{podell2024sdxl} ($1024^2$, latent) $\rightarrow$ $2048^2$}} \\
\rf{PixelDiT@1024 + bilinear} & \rf{3.12} & \rf{69.52} & \rf{480.7} & \rf{36.57} & \rf{SDXL@1024 + bilinear} & \rf{6.05} & \rf{61.28} & \rf{504.2} & \rf{39.98} \\
\rf{PixelDiT@2048, direct} & \rf{16.65} & \rf{n/a} & \rf{n/a} & \rf{-} & \rf{SDXL@2048, direct} & \rf{33.80} & \rf{53.64} & \rf{564.3} & \rf{-} \\
Real-ESRGAN & \textbf{3.46} & 71.02 & 549.9 & 32.45 & Real-ESRGAN & 6.38 & 61.09 & 547.8 & \textbf{34.81} \\
\oc \ours & \oc 9.79 & \oc \textbf{64.38} & \oc \textbf{472.8} & \oc \textbf{39.81} & DemoFusion~\cite{du2024demofusion} & 73.99 & 42.61 & 453.3 & 21.45 \\
 & & & & & DiffuseHigh~\cite{kim2025diffusehigh} & 40.13 & 44.61 & 479.7 & 24.91 \\
\midrule
\multicolumn{5}{@{}l@{\hspace{16pt}}}{\textit{In-house base ($512^2$) $\rightarrow$ $2048^2$}} & \multicolumn{5}{@{}l@{}}{\textit{SDXL ($1024^2$, latent) $\rightarrow$ $4096^2$}} \\
\rf{In-house@512 + bilinear} & \rf{6.48} & \rf{82.63} & \rf{562.3} & \rf{38.39} & \rf{SDXL@1024 + bilinear} & \rf{6.05} & \rf{72.46} & \rf{513.0} & \rf{40.51} \\
\rf{In-house@2048, direct} & \rf{108.33} & \rf{90.94} & \rf{741.3} & \rf{-} & \rf{SDXL@4096, direct} & \rf{-} & \rf{n/a} & \rf{n/a} & \rf{-} \\
Real-ESRGAN & \textbf{6.80} & 79.61 & 653.9 & 34.75 & Real-ESRGAN & 7.32 & 76.58 & 623.0 & \textbf{35.25} \\
\oc \ours & \oc 13.99 & \oc \textbf{60.63} & \oc \textbf{532.1} & \oc \textbf{42.37} & DemoFusion~\cite{du2024demofusion} & 664.0 & 53.76 & 497.2 & 20.51 \\
 & & & & & DiffuseHigh~\cite{kim2025diffusehigh} & 239.80 & 52.06 & 466.5 & 25.34 \\
\midrule
\multicolumn{5}{@{}l@{\hspace{16pt}}}{\textit{FLUX.1-dev~\cite{labs2024flux} ($1024^2$, latent) $\rightarrow$ $2048^2$}} & \multicolumn{5}{@{}l@{}}{\textit{FLUX.1-dev ($1024^2$, latent) $\rightarrow$ $4096^2$}} \\
\rf{FLUX.1-dev@1024 + bilinear} & \rf{15.80} & \rf{62.13} & \rf{565.8} & \rf{40.14} & \rf{FLUX.1-dev@1024 + bilinear} & \rf{15.80} & \rf{70.86} & \rf{519.0} & \rf{40.16} \\
\rf{FLUX.1-dev@2048, direct} & \rf{124.23} & \rf{58.43} & \rf{605.1} & \rf{-} & \rf{FLUX.1-dev@4096, direct} & \rf{-} & \rf{n/a} & \rf{n/a} & \rf{-} \\
Real-ESRGAN & 16.13 & 62.75 & 626.8 & \textbf{35.15} & Real-ESRGAN & 17.07 & 72.43 & 638.4 & \textbf{35.19} \\
HiFlow~\cite{bu2026hiflow} & 81.71 & 52.01 & 581.9 & 24.99 & HiFlow~\cite{bu2026hiflow} & 335.98 & 59.88 & 594.9 & 24.34 \\
\bottomrule
\end{tabular}
\end{adjustbox}
\vspace{-3mm}
\caption{\textbf{Other bases and higher resolutions.} On every pixel base, \ours adds more detail than Real-ESRGAN and
stays within 35 to 42\,dB of the base's image, while the training-free cascades on latent bases, DemoFusion,
DiffuseHigh and HiFlow, drift to 20 to 25\,dB from their previews. In each block,
the first row is the base's own sample, which serves as the preview, and the second is the base sampled directly at the
output size, which generates a different image. On the latent bases, the preview is the first stage of DemoFusion's or
HiFlow's own run, at the official settings. n/a: no usable image; -: not applicable or not measured. pFD$_\text{photo}$: DINOv2
distance of the same crops. The $4096^2$ output applies the prism branch twice, and the
second pass keeps the fidelity of the first: 38.85\,dB at both sizes. Evaluated on 1{,}000 prompts randomly sampled from G10k; Time: A100, batch 1.
\rf{Gray}: references, not ranked. \textbf{Bold}: best in each block; the blocks on latent bases compare only the
fidelity to the preview. Shaded: \ours.}
\label{tab:highres}
\vspace{-6mm}
\end{table*}

As shown in \cref{tab:highres}, the same prism branch improves every pixel base we tried: it adds more detail than
bilinear upsampling and Real-ESRGAN, and its output stays close to the base's image.
Prompt alignment stays at the base's level, as listed in the supplement.

\begin{figure}[t]
\centering

\includegraphics[width=\linewidth]{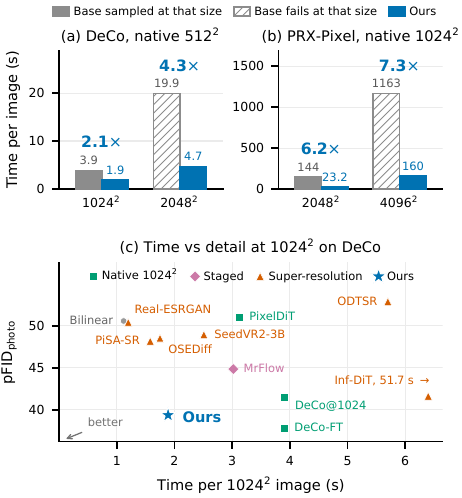}
\caption{\textbf{\ours is faster at every size, and no faster method gives more detail.} (a, b) Time per image when the base
is sampled directly at the target size, in gray and hatched where its sample breaks, and with \ours on that base, in blue.
(c) Time against pFID$_\text{photo}$ at $1024^2$ for methods of \cref{tab:main}. A100, batch 1.}
\label{fig:speed}
\vspace{-4mm}
\end{figure}

As shown in \cref{fig:speed}, the speed-up over sampling the base directly grows with the output size, because direct sampling
quadruples the tokens with every doubling of the side while \ours runs only the prism branch at the output size.
On PRX-Pixel, \ours reaches $2048^2$ $6.2\times$ faster with less than half the memory, and $4096^2$ $7.3\times$ faster
by applying the same prism branch twice.
Direct sampling also breaks at these sizes: DeCo and PixelDiT give no usable $2048^2$ image, and PRX-Pixel repeats subjects at
$2048^2$ and breaks down at $4096^2$.
Figure~8 in the supplement shows more $4096^2$ samples on the in-house base.

\noindent\textbf{Preview.}
The first row of each block in \cref{tab:highres} is the image a user sees first: the base's own sample, at the
base's own cost.
\ours delivers the full $2048^2$ image a few seconds later and matches this preview to more than 38\,dB.
A second pass of the prism branch reaches $4096^2$ at the same 38.85\,dB.
A model's own previews do not meet both requirements: in \cref{tab:main}, a low-resolution run, a short run and an
intermediate estimate of FLUX.1-dev each cost 25 to 35\,s per image and stay below 24\,dB from the final image.
DemoFusion also shows a $1024^2$ preview, but it then re-noises and regenerates the image: in
\cref{fig:cmp_demofusion} the chair and the drawings on the cups change between its preview and its output, while
\ours keeps what its preview shows.
Its $2048^2$ output is only 21.45\,dB from the preview, below 25\,dB for 91\% of the prompts, and arrives 68\,s later.

\subsection{Ablations}
\label{sec:exp_abl}

\Cref{tab:abl_head,tab:abl_sampling} change one part of \ours at a time.

\noindent\textbf{One loop with matched times is needed.}
Running the base on the high-resolution time grid instead of its own makes the coarse image drift, and the consistency
falls from 36.93 to 19.02\,dB.
Finishing the $512^2$ sample first and then re-noising it doubles the network calls and gives the highest
pFID$_\text{4o}$, because the prism branch then starts from a finished image, as super-resolution does.
Training with coarse-view noise independent of the high-resolution noise also adds less detail.

\noindent\textbf{The prism branch reads the base's tokens with pixel blocks.}
Reading only the base's coarse pixels instead of its tokens raises both patch FIDs, since a token encodes what the
prompt and the whole image imply for its patch.
With everything else equal, pixel-transformer blocks beat DiT blocks of matched size in both pFID$_\text{4o}$ and
NIQE.

\noindent\textbf{$4\times4$ elements balance detail and cost.}
Smaller elements add more detail at a higher cost.
$2\times2$ elements give a slightly lower pFID$_\text{4o}$ but take $1.8\times$ the sampling time and train
$3.2\times$ slower, while $16\times16$ elements are the fastest and have the highest pFID$_\text{4o}$, so we use
$4\times4$.

\noindent\textbf{LR blur adds detail.}
Without it, pFID$_\text{4o}$ and NIQE both rise: trained only on sharp pooled images, the prism branch adds too little
detail to the softer images the base samples.

\noindent\textbf{The residual is left unguided.}
Guiding the residual with the base's scale, $w_R=4$, lowers pFID$_\text{4o}$ slightly but nearly doubles the overshoot
around edges and slows sampling, because the prism branch then also runs on the unconditional tokens.
The supplement gives more ablations.

\begin{table}[t]
\centering
\footnotesize
\setlength{\tabcolsep}{3pt}

\begin{adjustbox}{max width=\linewidth}
\begin{tabular}{@{}lccccccc@{}}
\toprule
Variant & Params (M) & Train\,$\uparrow$ & Time (s)\,$\downarrow$ & pFID$_\text{4o}$\,$\downarrow$ & pFID$_\text{photo}$\,$\downarrow$ & NIQE\,$\downarrow$ & Cons.\,$\uparrow$ \\
\midrule
\multicolumn{8}{l}{\textit{Element size}} \\
$2{\times}2$ & 854.6 & 4.9 & 3.47 & 23.96 & 48.97 & 4.33 & 36.03 \\
\oursrow $4{\times}4$ (\ours) & 250.3 & 15.5 & 1.89 & 24.30 & 49.60 & 4.47 & 36.93 \\
$8{\times}8$ & 99.3 & 28.8 & 1.50 & 25.45 & 49.00 & 4.57 & 38.26 \\
$16{\times}16$ & 61.8 & 34.8 & 1.42 & 28.03 & 48.91 & 4.60 & 39.55 \\
\midrule
\multicolumn{8}{l}{\textit{Training input}} \\
No LR blur & 250.3 & 15.5 & 1.89 & 25.62 & 51.01 & 4.80 & 38.53 \\
\midrule
\multicolumn{8}{l}{\textit{Condition}} \\
Pixels only, no base tokens & 251.4 & 15.5 & 1.90 & 25.88 & 50.20 & 4.52 & 38.20 \\
\midrule
\multicolumn{8}{l}{\textit{Block type (single-pixel elements)}} \\
PiT blocks & 247.3 & 11.6 & 2.60 & 25.88 & 48.93 & 5.02 & 37.90 \\
DiT blocks, matched size & 233.5 & - & 1.87 & 28.03 & 49.34 & 5.22 & 38.88 \\
\bottomrule
\end{tabular}
\end{adjustbox}
\caption{\textbf{Design of the prism branch}, from $512^2$ to $1024^2$ on DeCo, 1{,}000 G10k prompts. Train: single-GPU training
throughput in img/s. Time: s/img, batch 1. NIQE: no-reference quality. The two block types are compared in one
setting, with single-pixel elements and $w_R{=}4$, so only the block differs. Shaded: \ours, the model of \cref{tab:main}.}
\label{tab:abl_head}
\end{table}

\begin{table}[t]
\centering
\footnotesize
\setlength{\tabcolsep}{3pt}

\begin{adjustbox}{max width=\linewidth}
\begin{tabular}{@{}lccccccc@{}}
\toprule
Sampler & NFE & Time (s)\,$\downarrow$ & pFID$_\text{4o}$\,$\downarrow$ & pFID$_\text{photo}$\,$\downarrow$ & NIQE\,$\downarrow$ & Cons.\,$\uparrow$ & Overshoot\,$\downarrow$ \\
\midrule
\oursrow \ours: native grid, one loop & 50 & 1.89 & 24.30 & 49.60 & 4.47 & 36.93 & 2.81 \\
\midrule
\multicolumn{8}{l}{\textit{Timestep matching}} \\
HR time grid & 50 & 1.89 & 24.70 & 48.17 & 4.67 & 19.02$^\ddagger$ & 2.83 \\
Two passes: $512^2$, then re-noise & 100 & 2.92 & 31.61 & 52.83 & 5.21 & 57.44$^\ast$ & 1.84 \\
Independent LR noise in training & 50 & 1.89 & 26.53 & 50.56 & 4.79 & 36.35 & 2.30 \\
\midrule
\multicolumn{8}{l}{\textit{Guidance of the residual}} \\
$w_R = 4$ (full CFG) & 50 & 2.43 & 23.76 & 48.09 & 4.46 & 33.68 & 5.33 \\
\bottomrule
\end{tabular}
\end{adjustbox}
\caption{\textbf{Sampling and timestep matching}, with the prism branch and subset of \cref{tab:abl_head}. Overshoot: RMS
overshoot around strong edges beyond the local range of the coarse image, in gray levels. Time: A100, batch 1; with
$w_R{=}1$ the unconditional residual has weight 0, so the prism branch runs once per step. $^\ddagger$The coarse
image itself drifts in structure. $^\ast$Block means fixed to the $512^2$ image by construction. Shaded: \ours.}
\label{tab:abl_sampling}
\vspace{-1mm}
\end{table}

\section{Conclusion}
\label{sec:conclusion}

We presented \ours, a unified denoising framework based on the observation that pixel space allows high-resolution
generation to be decoupled across resolutions.
It generates high-resolution images efficiently and keeps each image consistent with its generation preview.
With DeCo and PRX-Pixel as the coarse branch, it samples $2.1\times$ faster than DeCo at 1K and $7.3\times$ faster than PRX-Pixel at 4K, and it adds more fine detail than six super-resolution models.

{
    \small
    \bibliographystyle{ieeenat_fullname}
    \bibliography{main}

\begin{thebibliography}{64}
\providecommand{\natexlab}[1]{#1}
\providecommand{\url}[1]{\texttt{#1}}
\expandafter\ifx\csname urlstyle\endcsname\relax
  \providecommand{\doi}[1]{doi: #1}\else
  \providecommand{\doi}{doi: \begingroup \urlstyle{rm}\Url}\fi

\bibitem[Bertoin et~al.(2026)Bertoin, Frigg, Almaz{\'a}n, and
  Andres]{photoroom2026prx}
David Bertoin, Roman Frigg, Jon Almaz{\'a}n, and Eliot Andres.
\newblock Prx: an open-source text-to-image model, 2026.

\bibitem[Bu et~al.(2025)Bu, Ling, Zhou, Zhang, Wu, Dong, Zang, Cao, Lin, and
  Wang]{bu2026hiflow}
Jiazi Bu, Pengyang Ling, Yujie Zhou, Pan Zhang, Tong Wu, Xiaoyi Dong, Yuhang
  Zang, Yuhang Cao, Dahua Lin, and Jiaqi Wang.
\newblock Hiflow: Training-free high-resolution image generation with
  flow-aligned guidance.
\newblock In \emph{The Thirty-ninth Annual Conference on Neural Information
  Processing Systems}, 2025.

\bibitem[Cai and Garabito(2026)]{cai2026iris}
Hanqiu~Li Cai and Chema Garabito.
\newblock Iris-3b: Going beyond the latent with pixel-space diffusion training,
  conversion and fine-tuning.
\newblock \emph{arXiv preprint arXiv:2610.09450}, 2026.

\bibitem[Cai et~al.(2026)Cai, Chen, Gao, Gong, Li, Pan, Peng, Qiu, Yu, Zhang,
  et~al.]{cai2026hidream}
Qi Cai, Jingwen Chen, Chengmin Gao, Zijian Gong, Yehao Li, Yingwei Pan, Yi
  Peng, Zhaofan Qiu, Kai Yu, Yiheng Zhang, et~al.
\newblock Hidream-o1-image: A natively unified image generative foundation
  model with pixel-level unified transformer.
\newblock \emph{arXiv preprint arXiv:2605.11061}, 2026.

\bibitem[Chen et~al.(2024)Chen, Ge, Xie, Wu, Yao, Ren, Wang, Luo, Lu, and
  Li]{chen2024pixart}
Junsong Chen, Chongjian Ge, Enze Xie, Yue Wu, Lewei Yao, Xiaozhe Ren, Zhongdao
  Wang, Ping Luo, Huchuan Lu, and Zhenguo Li.
\newblock Pixart-$\sigma$: Weak-to-strong training of diffusion transformer for
  4k text-to-image generation.
\newblock In \emph{European Conference on Computer Vision}, pages 74--91.
  Springer, 2024.

\bibitem[Chen et~al.(2025{\natexlab{a}})Chen, Cai, Chen, Chen, Ji, Wang, Yang,
  and Wang]{chen2025sharegpt}
Junying Chen, Zhenyang Cai, Pengcheng Chen, Shunian Chen, Ke Ji, Xidong Wang,
  Yunjin Yang, and Benyou Wang.
\newblock Sharegpt-4o-image: Aligning multimodal models with gpt-4o-level image
  generation.
\newblock \emph{arXiv preprint arXiv:2506.18095}, 2025{\natexlab{a}}.

\bibitem[Chen et~al.(2025{\natexlab{b}})Chen, Xu, Pan, Hu, Qin, Goldstein,
  Huang, Zhou, Xie, Savarese, et~al.]{chen2025blip3}
Jiuhai Chen, Zhiyang Xu, Xichen Pan, Yushi Hu, Can Qin, Tom Goldstein, Lifu
  Huang, Tianyi Zhou, Saining Xie, Silvio Savarese, et~al.
\newblock Blip3-o: A family of fully open unified multimodal
  models-architecture, training and dataset.
\newblock \emph{arXiv preprint arXiv:2505.09568}, 2025{\natexlab{b}}.

\bibitem[Chen et~al.(2025{\natexlab{c}})Chen, Ge, Zhang, Sun, and
  Luo]{chen2025pixelflow}
Shoufa Chen, Chongjian Ge, Shilong Zhang, Peize Sun, and Ping Luo.
\newblock Pixelflow: Pixel-space generative models with flow.
\newblock \emph{arXiv preprint arXiv:2504.07963}, 2025{\natexlab{c}}.

\bibitem[Chen(2023)]{chen2023importance}
Ting Chen.
\newblock On the importance of noise scheduling for diffusion models.
\newblock \emph{arXiv preprint arXiv:2301.10972}, 2023.

\bibitem[Chen et~al.(2026)Chen, Zhu, Chen, Zhang, Chen, Zeng, Zhang, Wang,
  Yang, and Tai]{chen2026l2p}
Zhennan Chen, Junwei Zhu, Xu Chen, Jiangning Zhang, Jiawei Chen, Zhuoqi Zeng,
  Wei Zhang, Chengjie Wang, Jian Yang, and Ying Tai.
\newblock L2p: Unlocking latent potential for pixel generation.
\newblock \emph{arXiv preprint arXiv:2605.12013}, 2026.

\bibitem[Crowson et~al.(2024)Crowson, Baumann, Birch, Abraham, Kaplan, and
  Shippole]{crowson2024scalable}
Katherine Crowson, Stefan~Andreas Baumann, Alex Birch, Tanishq~Mathew Abraham,
  Daniel~Z Kaplan, and Enrico Shippole.
\newblock Scalable high-resolution pixel-space image synthesis with hourglass
  diffusion transformers.
\newblock \emph{arXiv preprint arXiv:2401.11605}, 2024.

\bibitem[Du et~al.(2024)Du, Chang, Hospedales, Song, and Ma]{du2024demofusion}
Ruoyi Du, Dongliang Chang, Timothy Hospedales, Yi-Zhe Song, and Zhanyu Ma.
\newblock Demofusion: Democratising high-resolution image generation with no
  \$\$\$.
\newblock In \emph{2024 IEEE/CVF Conference on Computer Vision and Pattern
  Recognition (CVPR)}, pages 6159--6168. IEEE, 2024.

\bibitem[Esser et~al.(2024)Esser, Kulal, Blattmann, Entezari, M{\"u}ller,
  Saini, Levi, Lorenz, Sauer, Boesel, et~al.]{esser2024scaling}
Patrick Esser, Sumith Kulal, Andreas Blattmann, Rahim Entezari, Jonas
  M{\"u}ller, Harry Saini, Yam Levi, Dominik Lorenz, Axel Sauer, Frederic
  Boesel, et~al.
\newblock Scaling rectified flow transformers for high-resolution image
  synthesis.
\newblock In \emph{Forty-first international conference on machine learning},
  2024.

\bibitem[Fang et~al.(2026)Fang, Chen, Yin, Hu, Yao, Zhang, Zhang, and
  Wang]{fang2026one}
Yushun Fang, Yuxiang Chen, Shibo Yin, Qiang Hu, Jiangchao Yao, Ya Zhang,
  Xiaoyun Zhang, and Yanfeng Wang.
\newblock One-step diffusion transformer for controllable real-world image
  super-resolution.
\newblock In \emph{Proceedings of the IEEE/CVF Conference on Computer Vision
  and Pattern Recognition}, pages 23440--23450, 2026.

\bibitem[Fu et~al.(2026)Fu, Wang, Guo, Zhou, Nie, and Wen]{fu2026frozen}
Zixuan Fu, Chong Wang, Lanqing Guo, Kailai Zhou, Jiahao Nie, and Bihan Wen.
\newblock A frozen pixel-space diffusion model can guide itself with its own
  samples.
\newblock \emph{arXiv preprint arXiv:2607.29122}, 2026.

\bibitem[Ghosh et~al.(2023)Ghosh, Hajishirzi, and Schmidt]{ghosh2023geneval}
Dhruba Ghosh, Hannaneh Hajishirzi, and Ludwig Schmidt.
\newblock Geneval: An object-focused framework for evaluating text-to-image
  alignment.
\newblock \emph{Advances in Neural Information Processing Systems},
  36:\penalty0 52132--52152, 2023.

\bibitem[Gu et~al.(2024)Gu, Zhai, Zhang, Susskind, and
  Jaitly]{gu2024matryoshka}
Jiatao Gu, Shuangfei Zhai, Yizhe Zhang, Joshua Susskind, and Navdeep Jaitly.
\newblock Matryoshka diffusion models.
\newblock In \emph{International Conference on Learning Representations}, pages
  30234--30262, 2024.

\bibitem[Guo et~al.(2024)Guo, He, Chen, Xia, Cun, Wang, Huang, Zhang, Wang,
  Chen, et~al.]{guo2024make}
Lanqing Guo, Yingqing He, Haoxin Chen, Menghan Xia, Xiaodong Cun, Yufei Wang,
  Siyu Huang, Yong Zhang, Xintao Wang, Qifeng Chen, et~al.
\newblock Make a cheap scaling: A self-cascade diffusion model for
  higher-resolution adaptation.
\newblock In \emph{European conference on computer vision}, pages 39--55.
  Springer, 2024.

\bibitem[Guo et~al.(2026)Guo, Ma, He, Fu, Fu, Huang, and Li]{guo2026pixelu}
Zipeng Guo, Lichen Ma, Yu He, Xiaolong Fu, Jingling Fu, Junshi Huang, and Yan
  Li.
\newblock Pixelu: A u-shaped transformer for efficient end-to-end pixel
  diffusion.
\newblock In \emph{European Conference on Computer Vision}, pages 425--442.
  Springer, 2026.

\bibitem[He et~al.(2024)He, Yang, Chen, Cun, Xia, Zhang, Wang, He, Chen, and
  Shan]{he2024scalecrafter}
Yingqing He, Shaoshu Yang, Haoxin Chen, Xiaodong Cun, Menghan Xia, Yong Zhang,
  Xintao Wang, Ran He, Qifeng Chen, and Ying Shan.
\newblock Scalecrafter: Tuning-free higher-resolution visual generation with
  diffusion models.
\newblock In \emph{International conference on learning representations}, pages
  37664--37684, 2024.

\bibitem[Ho and Salimans(2022)]{ho2022classifier}
Jonathan Ho and Tim Salimans.
\newblock Classifier-free diffusion guidance.
\newblock \emph{arXiv preprint arXiv:2207.12598}, 2022.

\bibitem[Ho et~al.(2022)Ho, Saharia, Chan, Fleet, Norouzi, and
  Salimans]{ho2022cascaded}
Jonathan Ho, Chitwan Saharia, William Chan, David~J Fleet, Mohammad Norouzi,
  and Tim Salimans.
\newblock Cascaded diffusion models for high fidelity image generation.
\newblock \emph{Journal of Machine Learning Research}, 23\penalty0
  (47):\penalty0 1--33, 2022.

\bibitem[Hoogeboom et~al.(2023)Hoogeboom, Heek, and
  Salimans]{hoogeboom2023simple}
Emiel Hoogeboom, Jonathan Heek, and Tim Salimans.
\newblock simple diffusion: End-to-end diffusion for high resolution images.
\newblock In \emph{International Conference on Machine Learning}, pages
  13213--13232. PMLR, 2023.

\bibitem[Hoogeboom et~al.(2025)Hoogeboom, Mensink, Heek, Lamerigts, Gao, and
  Salimans]{hoogeboom2025simpler}
Emiel Hoogeboom, Thomas Mensink, Jonathan Heek, Kay Lamerigts, Ruiqi Gao, and
  Tim Salimans.
\newblock Simpler diffusion: 1.5 fid on imagenet512 with pixel-space diffusion.
\newblock In \emph{2025 IEEE/CVF Conference on Computer Vision and Pattern
  Recognition (CVPR)}, pages 18062--18071. IEEE, 2025.

\bibitem[Hu et~al.(2024)Hu, Wang, Fang, Fu, Cheng, and Yu]{hu2024ella}
Xiwei Hu, Rui Wang, Yixiao Fang, Bin Fu, Pei Cheng, and Gang Yu.
\newblock Ella: Equip diffusion models with llm for enhanced semantic
  alignment.
\newblock \emph{arXiv preprint arXiv:2403.05135}, 2024.

\bibitem[Hwang et~al.(2024)Hwang, Park, and Jo]{hwang2024upsample}
Juno Hwang, Yong-Hyun Park, and Junghyo Jo.
\newblock Upsample guidance: Scale up diffusion models without training.
\newblock \emph{arXiv preprint arXiv:2404.01709}, 2024.

\bibitem[Jin et~al.(2025)Jin, Sun, Li, Xu, Xu, Jiang, Zhuang, Huang, Song, MU,
  and Lin]{jin2025pyramidal}
Yang Jin, Zhicheng Sun, Ningyuan Li, Kun Xu, Kun Xu, Hao Jiang, Nan Zhuang,
  Quzhe Huang, Yang Song, Yadong MU, and Zhouchen Lin.
\newblock Pyramidal flow matching for efficient video generative modeling.
\newblock In \emph{The Thirteenth International Conference on Learning
  Representations}, 2025.

\bibitem[Kim et~al.(2025)Kim, Hwang, Zhang, and Park]{kim2025diffusehigh}
Younghyun Kim, Geunmin Hwang, Junyu Zhang, and Eunbyung Park.
\newblock Diffusehigh: Training-free progressive high-resolution image
  synthesis through structure guidance.
\newblock In \emph{Proceedings of the AAAI conference on artificial
  intelligence}, pages 4338--4346, 2025.

\bibitem[Kouzelis et~al.(2025)Kouzelis, Kakogeorgiou, Gidaris, and
  Komodakis]{kouzelis2025eq}
Theodoros Kouzelis, Ioannis Kakogeorgiou, Spyros Gidaris, and Nikos Komodakis.
\newblock {EQ-VAE}: Equivariance regularized latent space for improved
  generative image modeling.
\newblock In \emph{International Conference on Machine Learning}, 2025.

\bibitem[Labs(2024)]{labs2024flux}
Black~Forest Labs.
\newblock Flux.
\newblock \emph{https://github.com/black-forest-labs/flux}, 2024.

\bibitem[Li and He(2026)]{li2026back}
Tianhong Li and Kaiming He.
\newblock Back to basics: Let denoising generative models denoise.
\newblock In \emph{Proceedings of the IEEE/CVF Conference on Computer Vision
  and Pattern Recognition}, pages 36115--36125, 2026.

\bibitem[Lin et~al.(2026)Lin, Zhang, Zhou, Zheng, Liu, Yang, Lin, Yang, and
  Nguyen]{lin2026dma}
Xin Lin, Zhifei Zhang, Yuqian Zhou, Haitian Zheng, Shaoteng Liu, Lehan Yang,
  Zhe Lin, Ming-Hsuan Yang, and Truong Nguyen.
\newblock Dma$^2$: Pixel-space distribution matching with adversarial and
  anchor losses.
\newblock \emph{arXiv preprint arXiv:2609.38156}, 2026.

\bibitem[Lipman et~al.(2022)Lipman, Chen, Ben-Hamu, Nickel, and
  Le]{lipman2022flow}
Yaron Lipman, Ricky~TQ Chen, Heli Ben-Hamu, Maximilian Nickel, and Matt Le.
\newblock Flow matching for generative modeling.
\newblock \emph{arXiv preprint arXiv:2210.02747}, 2022.

\bibitem[Liu et~al.(2022)Liu, Gong, and Liu]{liu2022flow}
Xingchao Liu, Chengyue Gong, and Qiang Liu.
\newblock Flow straight and fast: Learning to generate and transfer data with
  rectified flow.
\newblock \emph{arXiv preprint arXiv:2209.03003}, 2022.

\bibitem[Lu et~al.(2026)Lu, Wu, Wu, Wang, Ling, Fidler, and Ren]{lu2026pid}
Yifan Lu, Qi Wu, Jay~Zhangjie Wu, Zian Wang, Huan Ling, Sanja Fidler, and
  Xuanchi Ren.
\newblock Pid: Fast and high-resolution latent decoding with pixel diffusion.
\newblock \emph{arXiv preprint arXiv:2605.23902}, 2026.

\bibitem[Luo et~al.(2023)Luo, Tan, Huang, Li, and Zhao]{luo2023latent}
Simian Luo, Yiqin Tan, Longbo Huang, Jian Li, and Hang Zhao.
\newblock Latent consistency models: Synthesizing high-resolution images with
  few-step inference.
\newblock \emph{arXiv preprint arXiv:2310.04378}, 2023.

\bibitem[Ma et~al.(2026{\natexlab{a}})Ma, Wei, Wang, Zhang, and
  Tian]{ma2026deco}
Zehong Ma, Longhui Wei, Shuai Wang, Shiliang Zhang, and Qi Tian.
\newblock Deco: Frequency-decoupled pixel diffusion for end-to-end image
  generation.
\newblock In \emph{Proceedings of the IEEE/CVF Conference on Computer Vision
  and Pattern Recognition}, pages 43600--43610, 2026{\natexlab{a}}.

\bibitem[Ma et~al.(2026{\natexlab{b}})Ma, Xu, and Zhang]{ma2026pixelgen}
Zehong Ma, Ruihan Xu, and Shiliang Zhang.
\newblock Pixelgen: Improving pixel diffusion with perceptual supervision.
\newblock \emph{arXiv preprint arXiv:2602.02493}, 2026{\natexlab{b}}.

\bibitem[Mittal et~al.(2013)Mittal, Soundararajan, and Bovik]{mittal2012making}
Anish Mittal, Rajiv Soundararajan, and Alan~C. Bovik.
\newblock Making a “completely blind” image quality analyzer.
\newblock \emph{IEEE Signal Processing Letters}, 20\penalty0 (3):\penalty0
  209--212, 2013.

\bibitem[Peebles and Xie(2023)]{peebles2023scalable}
William Peebles and Saining Xie.
\newblock Scalable diffusion models with transformers.
\newblock In \emph{Proceedings of the IEEE/CVF International Conference on
  Computer Vision}, 2023.

\bibitem[Pernias et~al.(2024)Pernias, Rampas, Richter, Pal, and
  Aubreville]{pernias2024wurstchen}
Pablo Pernias, Dominic Rampas, Mats~L Richter, Christopher Pal, and Marc
  Aubreville.
\newblock W{\"u}rstchen: An efficient architecture for large-scale
  text-to-image diffusion models.
\newblock In \emph{International Conference on Learning Representations}, pages
  25097--25109, 2024.

\bibitem[Podell et~al.(2024)Podell, English, Lacey, Blattmann, Dockhorn,
  M{\"u}ller, Penna, and Rombach]{podell2024sdxl}
Dustin Podell, Zion English, Kyle Lacey, Andreas Blattmann, Tim Dockhorn, Jonas
  M{\"u}ller, Joe Penna, and Robin Rombach.
\newblock Sdxl: Improving latent diffusion models for high-resolution image
  synthesis.
\newblock In \emph{International Conference on Learning Representations}, pages
  1862--1874, 2024.

\bibitem[Ramesh et~al.(2022)Ramesh, Dhariwal, Nichol, Chu, and
  Chen]{ramesh2022hierarchical}
Aditya Ramesh, Prafulla Dhariwal, Alex Nichol, Casey Chu, and Mark Chen.
\newblock Hierarchical text-conditional image generation with clip latents.
\newblock \emph{arXiv preprint arXiv:2204.06125}, 2022.

\bibitem[Ren et~al.(2025)Ren, Goyal, Hu, Aumentado-Armstrong, Mohomed, and
  Levinshtein]{ren2025hallucination}
Weiming Ren, Raghav Goyal, Zhiming Hu, Tristan~Ty Aumentado-Armstrong, Iqbal
  Mohomed, and Alex Levinshtein.
\newblock Hallucination score: Towards mitigating hallucinations in generative
  image super-resolution.
\newblock \emph{arXiv preprint arXiv:2507.14367}, 2025.

\bibitem[Saharia et~al.(2022{\natexlab{a}})Saharia, Chan, Saxena, Li, Whang,
  Denton, Ghasemipour, Gontijo~Lopes, Karagol~Ayan, Salimans,
  et~al.]{saharia2022photorealistic}
Chitwan Saharia, William Chan, Saurabh Saxena, Lala Li, Jay Whang, Emily~L
  Denton, Kamyar Ghasemipour, Raphael Gontijo~Lopes, Burcu Karagol~Ayan, Tim
  Salimans, et~al.
\newblock Photorealistic text-to-image diffusion models with deep language
  understanding.
\newblock \emph{Advances in neural information processing systems},
  35:\penalty0 36479--36494, 2022{\natexlab{a}}.

\bibitem[Saharia et~al.(2022{\natexlab{b}})Saharia, Ho, Chan, Salimans, Fleet,
  and Norouzi]{saharia2022image}
Chitwan Saharia, Jonathan Ho, William Chan, Tim Salimans, David~J Fleet, and
  Mohammad Norouzi.
\newblock Image super-resolution via iterative refinement.
\newblock \emph{IEEE transactions on pattern analysis and machine
  intelligence}, 45\penalty0 (4):\penalty0 4713--4726, 2022{\natexlab{b}}.

\bibitem[Sauer et~al.(2024)Sauer, Lorenz, Blattmann, and
  Rombach]{sauer2024adversarial}
Axel Sauer, Dominik Lorenz, Andreas Blattmann, and Robin Rombach.
\newblock Adversarial diffusion distillation.
\newblock In \emph{European Conference on Computer Vision}, pages 87--103.
  Springer, 2024.

\bibitem[Sun et~al.(2025)Sun, Wu, Ma, Liu, Yi, and Zhang]{sun2025pixel}
Lingchen Sun, Rongyuan Wu, Zhiyuan Ma, Shuaizheng Liu, Qiaosi Yi, and Lei
  Zhang.
\newblock Pixel-level and semantic-level adjustable super-resolution: A
  dual-lora approach.
\newblock In \emph{2025 IEEE/CVF Conference on Computer Vision and Pattern
  Recognition (CVPR)}, pages 2333--2343. IEEE, 2025.

\bibitem[Teng et~al.(2024)Teng, Zheng, Ding, Hong, Wangni, Yang, and
  Tang]{teng2024relay}
Jiayan Teng, Wendi Zheng, Ming Ding, Wenyi Hong, Jianqiao Wangni, Zhuoyi Yang,
  and Jie Tang.
\newblock Relay diffusion: Unifying diffusion process across resolutions for
  image synthesis.
\newblock In \emph{International Conference on Learning Representations}, pages
  18885--18907, 2024.

\bibitem[Vaswani et~al.(2017)Vaswani, Shazeer, Parmar, Uszkoreit, Jones, Gomez,
  Kaiser, and Polosukhin]{vaswani2017attention}
Ashish Vaswani, Noam Shazeer, Niki Parmar, Jakob Uszkoreit, Llion Jones,
  Aidan~N Gomez, {\L}ukasz Kaiser, and Illia Polosukhin.
\newblock Attention is all you need.
\newblock \emph{Advances in neural information processing systems}, 30, 2017.

\bibitem[Wang et~al.(2024)Wang, Yue, Zhou, Chan, and Loy]{wang2024exploiting}
Jianyi Wang, Zongsheng Yue, Shangchen Zhou, Kelvin~CK Chan, and Chen~Change
  Loy.
\newblock Exploiting diffusion prior for real-world image super-resolution.
\newblock \emph{International Journal of Computer Vision}, 132\penalty0
  (12):\penalty0 5929--5949, 2024.

\bibitem[Wang et~al.(2026{\natexlab{a}})Wang, Lin, Lin, Ren, Wei, Yue, Zhou,
  Chen, Zhao, Yang, et~al.]{wang2026seedvr2}
Jianyi Wang, Shanchuan Lin, Zhijie Lin, Yuxi Ren, Meng Wei, Zongsheng Yue,
  Shangchen Zhou, Hao Chen, Yang Zhao, Ceyuan Yang, et~al.
\newblock Seedvr2: One-step video restoration via diffusion adversarial
  post-training.
\newblock In \emph{International Conference on Learning Representations}, pages
  40987--41009, 2026{\natexlab{a}}.

\bibitem[Wang et~al.(2026{\natexlab{b}})Wang, Gao, Zhu, Huang, and
  Wang]{wang2026pixnerd}
Shuai Wang, Ziteng Gao, Chenhui Zhu, Weilin Huang, and Limin Wang.
\newblock Pixnerd: Pixel neural field diffusion.
\newblock In \emph{International Conference on Learning Representations}, pages
  43559--43580, 2026{\natexlab{b}}.

\bibitem[Wang et~al.(2021)Wang, Xie, Dong, and Shan]{wang2021real}
Xintao Wang, Liangbin Xie, Chao Dong, and Ying Shan.
\newblock Real-esrgan: Training real-world blind super-resolution with pure
  synthetic data.
\newblock In \emph{2021 IEEE/CVF International Conference on Computer Vision
  Workshops (ICCVW)}, pages 1905--1914. IEEE, 2021.

\bibitem[Wang et~al.(2026{\natexlab{c}})Wang, Zhao, Lu, Zhou, Ma, and
  He]{minit2i2026}
Xianbang Wang, Hanhong Zhao, Yiyang Lu, Kangyang Zhou, Linrui Ma, and Kaiming
  He.
\newblock Minit2i: A minimalist baseline for text-to-image generation,
  2026{\natexlab{c}}.

\bibitem[Wu et~al.(2024)Wu, Sun, Ma, and Zhang]{wu2024one}
Rongyuan Wu, Lingchen Sun, Zhiyuan Ma, and Lei Zhang.
\newblock One-step effective diffusion network for real-world image
  super-resolution.
\newblock \emph{Advances in Neural Information Processing Systems},
  37:\penalty0 92529--92553, 2024.

\bibitem[Xie et~al.(2025)Xie, Chen, Chen, Cai, Tang, Lin, Zhang, Li, Zhu, Lu,
  et~al.]{xie2025sana}
Enze Xie, Junsong Chen, Junyu Chen, Han Cai, Haotian Tang, Yujun Lin, Zhekai
  Zhang, Muyang Li, Ligeng Zhu, Yao Lu, et~al.
\newblock Sana: Efficient high-resolution text-to-image synthesis with linear
  diffusion transformers.
\newblock In \emph{The Thirteenth International Conference on Learning
  Representations}, 2025.

\bibitem[Yang et~al.(2026)Yang, Qi, Zhang, Li, Yang, Li, Kong, Zheng, Zhang,
  Lin, et~al.]{yang2026pixeldense}
Lehan Yang, Daiqing Qi, Wenhao Zhang, Avery Li, Yiqing Yang, Yifan Li, Yu Kong,
  Haitian Zheng, Zhifei Zhang, Zhe Lin, et~al.
\newblock Pixeldense: Dense prediction as representation alignment for pixel
  diffusion.
\newblock \emph{arXiv preprint arXiv:2610.00483}, 2026.

\bibitem[Yang et~al.(2024)Yang, Jiang, Hong, Teng, Zheng, Dong, Ding, and
  Tang]{yang2024inf}
Zhuoyi Yang, Heyang Jiang, Wenyi Hong, Jiayan Teng, Wendi Zheng, Yuxiao Dong,
  Ming Ding, and Jie Tang.
\newblock Inf-dit: Upsampling any-resolution image with memory-efficient
  diffusion transformer.
\newblock In \emph{European Conference on Computer Vision}, pages 141--156.
  Springer, 2024.

\bibitem[Ye et~al.(2026)Ye, Fei, and Zhu]{ye2026ultraflux}
Tian Ye, Song Fei, and Lei Zhu.
\newblock Ultraflux: Data-model co-design for high-quality native 4k
  text-to-image generation across diverse aspect ratios.
\newblock In \emph{Proceedings of the IEEE/CVF Conference on Computer Vision
  and Pattern Recognition}, pages 22070--22079, 2026.

\bibitem[Yu et~al.(2026)Yu, Xiong, Nie, Sheng, Liu, and Luo]{yu2026pixeldit}
Yongsheng Yu, Wei Xiong, Weili Nie, Yichen Sheng, Shiqiu Liu, and Jiebo Luo.
\newblock Pixeldit: Pixel diffusion transformers for image generation.
\newblock In \emph{Proceedings of the IEEE/CVF Conference on Computer Vision
  and Pattern Recognition}, pages 14273--14282, 2026.

\bibitem[Zhang et~al.(2025)Zhang, Huang, Liu, Guo, and
  Huang]{zhang2025diffusion}
Jinjin Zhang, Qiuyu Huang, Junjie Liu, Xiefan Guo, and Di Huang.
\newblock Diffusion-4k: Ultra-high-resolution image synthesis with latent
  diffusion models.
\newblock In \emph{2025 IEEE/CVF Conference on Computer Vision and Pattern
  Recognition (CVPR)}, pages 23464--23473. IEEE, 2025.

\bibitem[Zhao et~al.(2026)Zhao, Molodyk, Xue, and Chen]{zhao2026laplacian}
Zelin Zhao, Petr Molodyk, Haotian Xue, and Yongxin Chen.
\newblock Laplacian multi-scale flow matching for generative modeling.
\newblock \emph{arXiv preprint arXiv:2602.19461}, 2026.

\bibitem[Zheng et~al.(2026)Zheng, Liu, Ding, Feng, Lin, Guo, and
  Qin]{zheng2026multi}
Xingyu Zheng, Xianglong Liu, Yifu Ding, Weilun Feng, Junqing Lin, Jinyang Guo,
  and Haotong Qin.
\newblock Multi-resolution flow matching: Training-free diffusion acceleration
  via staged sampling.
\newblock \emph{arXiv preprint arXiv:2607.01642}, 2026.

\end{thebibliography}
}

\end{document}